\documentclass{bmvc2k}

\usepackage{booktabs}
\usepackage{multirow}
\usepackage{amsmath,amssymb}
\usepackage{xspace}
\usepackage{tikz}
\usetikzlibrary{arrows.meta,positioning,fit,calc}

\title{Query Budget and Feedback Reliability in Active Test-Time Adaptation Under Natural Domain Shift}

\addauthor{Samuel Babalola}{sbabalola@alueducation.com}{1}
\addauthor{Akachi David Nwanze}{d.akachi@alustudent.com}{1}
\addauthor{Anjeline Noel Odero}{a.odero@alustudent.com}{1}
\addauthor{Oche David Ankeli}{o.ankeli@alustudent.com}{1}
\addauthor{Marvin Ogore}{mogore@alueducation.com}{1}
\addinstitution{African Leadership University\\Kigali, Rwanda}

\runninghead{Babalola et al.}{Query Budget and Feedback Reliability in Active TTA}

\def\ie{\emph{i.e}\bmvaOneDot}
\def\etal{\emph{et al}\bmvaOneDot}

\newcommand{\DtoH}{\mathrm{D{\to}H}}
\newcommand{\pp}{\,pp\xspace}
\begin{document}

\maketitle

\begin{abstract}
Active test-time adaptation (TTA) methods that incorporate binary human feedback, such as BiTTA, are typically evaluated on controlled benchmarks built from synthetic corruptions. We study how such methods behave under a real, naturally occurring domain shift using cassava leaf images collected in two annual surveys in Uganda, where feedback is both limited and potentially unreliable. We first show that aggregate accuracy can be misleading in this setting. On the target survey, accuracy stays close to the source held-out accuracy (78.8\% versus 81.1\%), yet macro-F1 is only 0.690 and 8.6\% of diseased leaves are classified as healthy, more than the number of genuinely healthy leaves in the stream. We then compare BiTTA with seven published TTA baselines under an identical feedback budget over five seeds. Among the methods evaluated, only BiTTA improves macro-F1 over not adapting at all, by approximately 4 percentage points, while every other method, including free batch-normalization recalibration, falls below the unadapted model. Finally, using five random seeds, we examine how feedback reliability and query quantity affect BiTTA's adaptation. Both factors have large, significant main effects. Increasing feedback noise from clean to highly noisy feedback reduces macro-F1 by 4.7 percentage points, while increasing the query budget from minimal to generous levels improves macro-F1 by 4.9 percentage points. Performance is not strictly monotonic across intermediate budgets, though the specific location of non-monotonicity is itself unstable across experiments, consistent with sampling variability rather than a fixed effect. A monotonic relationship between larger budgets and smaller noise costs is statistically supported (Spearman $\rho=-0.52$, $p=0.004$), but a formal noise-by-budget interaction test does not reach significance ($p=0.07$), so we treat the interaction as suggestive rather than established. These results provide an empirical basis for understanding the behavior and limitations of feedback-driven TTA in resource-constrained agricultural settings.
\end{abstract}

\section{Introduction}
\label{sec:intro}

Deployed vision models rarely see test data drawn from their training distribution, and their accuracy degrades under distribution shift~\cite{hendrycks2019benchmarking,koh2021wilds}. Test-time adaptation (TTA) addresses this by updating a deployed model on the unlabeled test stream itself, for example by re-estimating normalization statistics or minimizing prediction entropy~\cite{nado2020bn,wang2021tent}. Purely unsupervised updates can, however, reinforce the model's own errors when the shift is large. Active TTA therefore allows the model to query a small number of test samples for supervision~\cite{gui2024atta}, and binary-feedback TTA reduces the cost of each query further by asking an annotator only whether a prediction is correct~\cite{lee2025bitta}.

Any deployment of active TTA must decide how much feedback to request, and in practice that feedback is neither plentiful nor perfect. Annotation time is scarce, so the query budget is small, and human confirmations are occasionally wrong, so the feedback is noisy. Active learning has long studied limited budgets~\cite{settles2009active} and imperfect oracles~\cite{sheng2008getanother}, and BiTTA's own evaluation varies feedback error and feedback quantity one factor at a time~\cite{lee2025bitta}. How the reliability and the quantity of feedback jointly shape adaptation, and whether additional queries can offset unreliable feedback, remains insufficiently characterized.

This question is also usually studied on synthetic corruption benchmarks~\cite{hendrycks2019benchmarking}, whereas real deployments face naturally occurring shifts that combine changes in imaging conditions, class prevalence and annotation practice. Benchmarks of in-the-wild and temporal shift show that such shifts cause substantial degradation that is not captured by corruption benchmarks~\cite{koh2021wilds,yao2022wildtime}. Evaluating feedback-driven TTA under a natural shift, and with metrics that expose class-level failures rather than aggregate accuracy alone, is therefore necessary to understand how it behaves in practice.

We use cassava disease classification as the empirical testbed for this question. Smartphone-based recognition of cassava diseases is a resource-constrained application in which feedback from extension officers or experienced farmers is naturally binary, limited and imperfect, and two public collections of farmer photographs from Ugandan fields, gathered in different survey years with the same five classes~\cite{mwebaze2019icassava,kaggle2020cassava}, provide a natural cross-year shift with a shared label space. Using this testbed, we first ask how the natural shift affects deployment-relevant errors and what aggregate accuracy conceals (RQ1). We then ask how existing feedback-driven TTA methods compare when given an identical binary-feedback budget (RQ2). Finally, and centrally, we ask how the reliability and quantity of binary feedback affect active TTA under this shift (RQ3). We do not propose a new algorithm, and we do not claim novelty for active TTA, binary feedback or annotation budgets as research directions. Our main contributions are as follows:
\begin{enumerate}\setlength\itemsep{0pt}
\item We evaluate active TTA under a naturally occurring cross-year shift and show that aggregate accuracy can conceal deployment-relevant degradation, in particular diseased leaves being classified as healthy (Section~\ref{sec:res-shift}).
\item We compare BiTTA with seven published TTA baselines under an identical binary-feedback budget and find that only BiTTA improves macro-F1 over both the unadapted model and batch-normalization recalibration (Section~\ref{sec:res-baselines}).
\item Using a $4\times6$ grid of feedback error rates and query budgets with five seeds, we show that both factors have significant main effects, that the budget response is not strictly monotonic under noise, and that a noise $\times$ budget interaction is suggested but not established (Sections~\ref{sec:res-noise}--\ref{sec:res-interaction}).
\end{enumerate}

\section{Related Work}
\label{sec:related}

\subsection{Test-Time Adaptation}
Fully test-time adaptation updates a source model using only unlabeled target data. Re-estimating batch-normalization (BN) statistics on target batches is a simple and strong baseline~\cite{nado2020bn,schneider2020bn}. TENT minimizes prediction entropy by updating BN affine parameters~\cite{wang2021tent}. EATA filters unreliable and redundant samples and regularizes important weights to limit forgetting~\cite{niu2022eata}. CoTTA targets continually changing domains with averaged teacher predictions and stochastic restoration of source weights~\cite{wang2022cotta}. SAR stabilizes adaptation in dynamic wild settings through reliable entropy minimization and sharpness awareness~\cite{niu2023sar}, RoTTA addresses correlated and gradually changing test streams~\cite{yuan2023rotta}, and SoTTA makes adaptation robust to noisy samples in the stream~\cite{gong2023sotta}. These methods are most commonly evaluated on synthetic corruption benchmarks such as CIFAR-10-C~\cite{hendrycks2019benchmarking}.

\subsection{Active Test-Time Adaptation}
Active TTA incorporates a small number of labeled test samples into the TTA loop. SimATTA~\cite{gui2024atta} formalizes the setting and provides a theoretical analysis together with an algorithm based on sample-entropy balancing. EATTA~\cite{wang2025eatta} annotates a single sample per batch for long-term adaptation, CPATTA~\cite{shi2025cpatta} uses conformal prediction to guide annotation, and EMAC~\cite{tan2026emac} studies active universal TTA, in which domain shift is combined with previously unseen classes in the test stream. BiTTA~\cite{lee2025bitta} replaces full labels with binary feedback on whether a prediction is correct. It queries the least confident samples under Monte Carlo (MC) dropout~\cite{gal2016dropout} and uses a reinforcement-learning formulation to balance feedback-guided adaptation with self-adaptation on confident samples (Section~\ref{sec:setting}). Its evaluation varies feedback error and feedback quantity in separate one-factor analyses. More broadly, the active learning literature has long studied query budgets~\cite{settles2009active} and imperfect oracles~\cite{sheng2008getanother}. Our study does not add a new mechanism to this line of work. It characterizes how an existing binary-feedback method responds to jointly varied feedback reliability and quantity under a natural shift.

\subsection{TTA Under Natural Domain Shifts}
Benchmarks such as WILDS~\cite{koh2021wilds} and Wild-Time~\cite{yao2022wildtime} show that natural and temporal distribution shifts cause substantial degradation that existing robustness methods only partially close. In plant disease recognition, a large gap between curated and field images was reported early~\cite{mohanty2016plant}. The two cassava collections used here were released for public challenges~\cite{mwebaze2019icassava,kaggle2020cassava} and have mostly been used for within-collection classification. We use them as source and target domains to obtain a natural cross-year shift with a shared label space.

\section{Real-World TTA Setting}
\label{sec:setting}

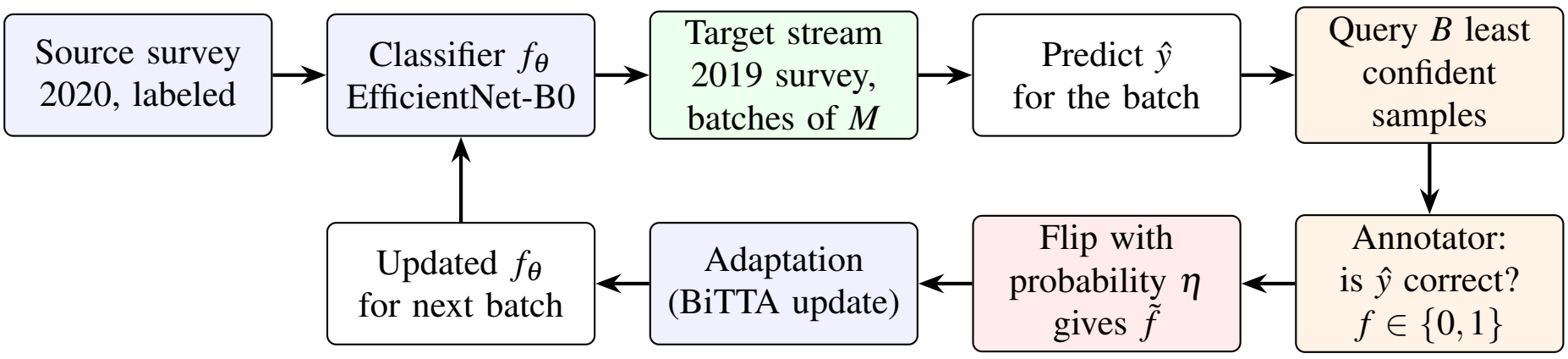
\begin{figure}[t]
\centering
\begin{tikzpicture}[
  box/.style={draw, rounded corners=2pt, align=center, font=\footnotesize, minimum height=0.95cm, text width=1.95cm, inner sep=2pt, fill=#1},
  box/.default=white,
  arr/.style={-{Stealth[length=2mm]}, thick},
  lab/.style={font=\scriptsize}
]
\node[box=blue!6] (src) {Source survey\\2020, labeled};
\node[box=blue!6, right=0.42cm of src] (model) {Classifier $f_\theta$\\EfficientNet-B0};
\node[box=green!7, right=0.42cm of model] (stream) {Target stream\\2019 survey,\\batches of $M$};
\node[box, right=0.42cm of stream] (pred) {Predict $\hat y$\\for the batch};
\node[box=orange!10, right=0.42cm of pred] (query) {Query $B$ least\\confident samples};
\node[box=orange!10, below=0.55cm of query] (human) {Annotator:\\is $\hat y$ correct?\\$f\in\{0,1\}$};
\node[box=red!8, left=0.42cm of human] (noise) {Flip with\\probability $\eta$\\gives $\tilde f$};
\node[box=blue!6, left=0.42cm of noise] (adapt) {Adaptation\\(BiTTA update)};
\node[box, left=0.42cm of adapt] (upd) {Updated $f_\theta$\\for next batch};
\draw[arr] (src) -- (model);
\draw[arr] (model) -- (stream);
\draw[arr] (stream) -- (pred);
\draw[arr] (pred) -- (query);
\draw[arr] (query) -- (human);
\draw[arr] (human) -- (noise);
\draw[arr] (noise) -- (adapt);
\draw[arr] (adapt) -- (upd);
\draw[arr] (upd.north) -- (upd.north |- pred.south);
\end{tikzpicture}
\caption{The active TTA setting studied in this paper. A classifier trained on the 2020 cassava survey is deployed on a stream from the 2019 survey. For each adaptation batch of $M$ images, $B$ samples are queried, and an annotator states whether the model's prediction is correct. This binary feedback is corrupted with probability $\eta$ before it reaches the adaptation step. We vary $\eta$ (reliability) and $B$ (quantity).}
\label{fig:setting}
\end{figure}

\subsection{Cassava Disease Classification Task}
The label space is $\mathcal{Y}=\{\mathrm{CBB},\mathrm{CBSD},\mathrm{CGM},\mathrm{CMD},\mathrm{H}\}$, namely cassava bacterial blight, cassava brown streak disease, the CGM class, cassava mosaic disease and healthy. We write $\mathcal{Y}_D=\mathcal{Y}\setminus\{\mathrm{H}\}$ for the four disease classes. The documentation of the two collections expands the acronym CGM differently. The iCassava 2019 paper defines it as cassava green mite damage~\cite{mwebaze2019icassava}, whereas the 2020 competition documentation refers to cassava green mottle~\cite{kaggle2020cassava}. The class occupies the same index in both collections. A small visual sample suggested the class may not be semantically identical across collections, but we keep the five-class mapping because CGM is recognized reliably on the target (Section~\ref{sec:res-shift}). Table~\ref{tab:data} summarizes the data.

\begin{table}[t]
\centering
\small
\begin{tabular}{@{}lll@{}}
\toprule
 & Source domain & Target domain \\
\midrule
Collection & Cassava Leaf Disease Classification~\cite{kaggle2020cassava} & iCassava 2019~\cite{mwebaze2019icassava} \\
Survey year & 2020 & 2019 \\
Images used & 21,397 labeled images & 4,994 labeled images (after duplicate \\
 & & screening, Section~\ref{sec:protocol-src}) \\
Split & 85\% training / 15\% held-out validation & single online stream \\
Class shares & CMD is the majority class & CBB 8.2\%, CBSD 26.2\%, CGM 12.9\%, \\
 & & CMD 46.4\%, H 6.3\% \\
Imaging & \multicolumn{2}{l}{farmer smartphone photographs from fields in Uganda (both domains)} \\
\bottomrule
\end{tabular}
\caption{Datasets and domain-shift characteristics. The target is the labeled training split of iCassava 2019~\cite{mwebaze2019icassava} after removing images duplicated in the source collection. Target class shares are computed over the 4,992 evaluated samples (Section~\ref{sec:evalprot}).}
\label{tab:data}
\end{table}

\subsection{Natural Temporal Domain Shift}
Let $\mathcal{D}_S=\{(x_i,y_i)\}_{i=1}^{N_S}$ denote the labeled source data with $N_S=21{,}397$, and let $\mathcal{D}_T=\{x_t\}_{t=1}^{N_T}$ denote the target stream with $N_T=4{,}994$, whose labels $y_t$ are hidden from the learner and used only for evaluation and for simulating feedback. The source and target samples are drawn from joint distributions $P_S(X,Y)$ and $P_T(X,Y)$ with
\begin{equation}
P_S(X,Y)\neq P_T(X,Y), \qquad \mathcal{Y}_S=\mathcal{Y}_T=\mathcal{Y}.
\label{eq:shift}
\end{equation}
The shift is natural. Both collections were gathered in Uganda with smartphone photographs taken by farmers~\cite{mwebaze2019icassava}, but in different survey years, so the difference combines changes in image appearance, class prevalence and, possibly, annotation semantics. It is a cross-year shift from the 2020 survey back to the 2019 survey, not a forward-in-time deployment, and it is softer than a cross-country or cross-sensor shift. We make no assumption about which factor of Eq.~\eqref{eq:shift} dominates.

\subsection{Binary Feedback Protocol}
The target stream is processed online in consecutive batches $\mathcal{B}_1,\mathcal{B}_2,\dots$ of $M$ samples. Before any update on batch $\mathcal{B}_k$, the current model $f_{\theta_{k-1}}$ predicts $\hat y=\arg\max_{c} f_{\theta_{k-1}}(c\mid x)$ for every $x\in\mathcal{B}_k$, and these predictions are the ones evaluated. Following BiTTA~\cite{lee2025bitta}, the MC-dropout policy $\pi_\theta(c\mid x)$ is the mean softmax output over $N=4$ stochastic forward passes, and the confidence of a sample is $C(x)=\pi_\theta(\hat y\mid x)$. The query set is the $B$ least confident samples in the batch,
\begin{equation}
\mathcal{Q}_k=\operatorname*{arg\,min}_{\mathcal{Q}\subseteq\mathcal{B}_k,\;|\mathcal{Q}|=B}\;\sum_{x\in\mathcal{Q}} C(x).
\label{eq:query}
\end{equation}
For each $x\in\mathcal{Q}_k$ with true label $y$, the ideal binary feedback is
\begin{equation}
f(x)=\mathbb{1}\left[\hat y=y\right]\in\{0,1\},
\label{eq:feedback}
\end{equation}
so the annotator states whether the prediction is correct but never reveals the class. The model is then updated, $\theta_k=\mathcal{U}\big(\theta_{k-1};\,\mathcal{B}_k,\{(x,\tilde f(x))\}_{x\in\mathcal{Q}_k}\big)$, where $\mathcal{U}$ is the adaptation rule of the method and $\tilde f$ is the observed feedback defined below. In BiTTA, queried samples with positive feedback are adapted towards their prediction with a cross-entropy term, queried samples with negative feedback are adapted away from it, and confident unqueried samples whose deterministic and MC-dropout predictions agree contribute a self-adaptation term~\cite{lee2025bitta}.

\subsection{Feedback Noise Model}
Real confirmations are sometimes wrong. We model this with a symmetric flip of the binary signal, applied independently to each queried sample,
\begin{equation}
\tilde f(x)=
\begin{cases}
f(x), & \text{with probability } 1-\eta,\\
1-f(x), & \text{with probability } \eta,
\end{cases}
\label{eq:noise}
\end{equation}
where $\eta\in[0,1)$ is the feedback error rate. This is the flip applied by the feedback-error option of the reference implementation before feedback reaches the method's memory. Under Eq.~\eqref{eq:noise}, a correct prediction reported as incorrect pushes the model away from the true class, and an incorrect prediction reported as correct reinforces an error. The model does not depend on the class, the image or the annotator, so it does not capture asymmetric or class-correlated disagreement.

\subsection{Query Budget}
The query budget $B$ is the number of samples queried per adaptation batch, $|\mathcal{Q}_k|=B$. With batches of $M$ samples, the fraction of the stream that receives feedback is $\rho=B/M$, and the total number of queries over the stream is approximately $B\,N_T/M$. We use $M=16$ (Section~\ref{sec:protocol-src}), so $B\in\{1,2,3,4,5,8\}$ corresponds to labeling fractions from $6.25\%$ to $50\%$. The larger budgets are therefore generous for a practical deployment, and we include them to observe behavior at the upper end rather than as recommended operating points.

\subsection{Evaluation Metrics}
Let $P_c$ and $R_c$ denote the precision and recall of class $c$ computed over all predictions of a run. The primary metric is macro-F1,
\begin{equation}
\text{Macro-F1}=\frac{1}{|\mathcal{Y}|}\sum_{c\in\mathcal{Y}}\frac{2P_cR_c}{P_c+R_c},
\label{eq:macrof1}
\end{equation}
which weights the rare classes (CBB and healthy) equally with the dominant CMD class. Accuracy is reported as a secondary metric. As a complementary, deployment-relevant metric we report the disease-to-healthy error, the fraction of truly diseased samples that are predicted as healthy,
\begin{equation}
\DtoH=\frac{\sum_{t}\mathbb{1}\left[y_t\in\mathcal{Y}_D\right]\mathbb{1}\left[\hat y_t=\mathrm{H}\right]}{\sum_{t}\mathbb{1}\left[y_t\in\mathcal{Y}_D\right]}.
\label{eq:dtoh}
\end{equation}
A missed disease can leave an infected plant untreated, so this error matters more in practice than the reverse. $\DtoH$ is not sufficient on its own, since a model that almost never predicts healthy trivially attains a low value, so we read it together with macro-F1 and healthy precision and recall.

\section{Experimental Protocol}
\label{sec:protocol}

\subsection{Source Model Training}
\label{sec:protocol-src}
All experiments build on the official BiTTA implementation~\cite{lee2025bitta}. We first validated our environment (PyTorch 2.11.0 with CUDA 12.8) by reproducing BiTTA on CIFAR-10-C~\cite{hendrycks2019benchmarking}, obtaining an average accuracy of 87.12\% over the 15 corruptions for seed 0, in line with the range reported in the original paper (details in Appendix~\ref{app:impl}). Before constructing the target evaluation stream, we screened the iCassava 2019 images against the source collection using perceptual hashing (64-bit pHash, with pairs at Hamming distance $\leq5$ flagged as matches). This identified 597 images with an exact or near-exact match in the source collection and a further 65 near-duplicate images, 662 images in total, which were excluded from the target stream, leaving the 4,994 images used throughout Section~\ref{sec:results}. The source model is EfficientNet-B0~\cite{tan2019efficientnet}, chosen for its suitability for edge deployment. Because BiTTA's confidence estimate relies on MC dropout that stays active at inference time, we added dropout between groups of MBConv stages and after the head convolution (four injection points, mirroring the four injection points of BiTTA's ResNet variant) and verified that repeated forward passes on the same input differ in evaluation mode. The model was trained on the source training split for 30 epochs at $224\times224$ resolution, with 15\% of the source images held out at random for validation. We added best-checkpoint selection on validation accuracy to the training loop. Validation accuracy peaked at 81.10\% at epoch 23, and this checkpoint is used for all adaptation runs. Adaptation uses an update interval and memory size of $M=16$ samples and runs on an NVIDIA L4 GPU, since it exceeded the memory of a 16\,GB T4 at $224\times224$ (Appendix~\ref{app:impl}).

\subsection{TTA Methods and Matched Feedback Budget}
We compare nine configurations. \emph{Unadapted} denotes the source model without any test-time adaptation. \emph{BN Stats}~\cite{nado2020bn} re-estimates BN statistics on target batches with a momentum of 0.3, following the BiTTA protocol, and uses no feedback. TENT~\cite{wang2021tent}, CoTTA~\cite{wang2022cotta}, SAR~\cite{niu2023sar}, EATA~\cite{niu2022eata}, RoTTA~\cite{yuan2023rotta} and SoTTA~\cite{gong2023sotta} are unsupervised TTA methods that we equip with binary feedback following the protocol of Lee \etal~\cite{lee2025bitta}. Queried samples with positive feedback add a cross-entropy loss on the prediction, and those with negative feedback add a complementary-label loss~\cite{kim2019nlnl}. SimATTA\_BIN is the binary-feedback variant of SimATTA~\cite{gui2024atta} provided in the BiTTA implementation. BiTTA~\cite{lee2025bitta} is run with balancing coefficients $\alpha=\beta=1$ and one adaptation epoch per batch (the original default is three epochs, with comparable accuracy reported for one epoch and a scaled learning rate). All methods use the implementations in the reference code base with the fixes listed in Appendix~\ref{app:baselines}. All feedback-using methods receive the same stream, the same source checkpoint, the same query budget of $B=3$ samples per adaptation batch and noise-free feedback ($\eta=0$). BN Stats and the unadapted model receive no feedback. Every method is run with seeds $\{0,1,2,3,4\}$, and the BiTTA values are those of the $\eta=0$, $B=3$ cell of the main grid (Section~\ref{sec:grid}). SimATTA\_BIN completed only seed 0 (Section~\ref{sec:res-baselines}). Baselines use the hyperparameters supplied in the reference implementation and are not re-tuned for this natural shift; per-method tuning of learning rate, update frequency, or the way binary feedback is integrated into each method's loss could change the picture, and the comparison therefore covers one setting under a matched protocol and is not a general ranking of TTA methods.

\subsection{Evaluation Protocol}
\label{sec:evalprot}
All adaptation results are computed from the cumulative online predictions, \ie the prediction recorded for each target sample when it arrives and before the model is updated on its batch. Macro-F1, accuracy and $\DtoH$ are computed over the full stream from these recorded predictions and their true labels. We use this protocol, rather than re-evaluating a final checkpoint, because the stream is also the adaptation data. A final checkpoint re-evaluated on the same stream has already adapted on those samples and does not constitute an independent held-out test. It also avoids reloading checkpoints whose BN statistics are not meaningful for some methods (Appendix~\ref{app:baselines}). Unadapted results are unaffected by this choice. Because the stream is processed in batches of $M=16$, the final partial batch of 2 images is not processed, so all reported metrics are computed over $312\times16=4{,}992$ of the 4,994 target images. This applies identically to every method and seed.

\subsection{Noise $\times$ Query-Budget Experiment}
\label{sec:grid}
Table~\ref{tab:grid-config} lists the factorial design used to study RQ3. Each cell is run with five seeds, which control the adaptation-time randomness, including MC dropout, the feedback flips of Eq.~\eqref{eq:noise} and the stream order. All seeds share one source checkpoint. All other settings are identical across cells.

\begin{table}[!htb]
\centering
\small
\begin{tabular}{@{}ll@{}}
\toprule
Factor or setting & Values \\
\midrule
Feedback error rate $\eta$ & $\{0.0,\,0.1,\,0.2,\,0.3\}$ \\
Query budget $B$ (per batch of $M=16$) & $\{1,\,2,\,3,\,4,\,5,\,8\}$, \ie $\rho\in\{6.25,12.5,18.75,25,31.25,50\}\%$ \\
Seeds & $\{0,\,1,\,2,\,3,\,4\}$ \\
Runs & $4\times6\times5=120$ \\
Method, backbone, source checkpoint & BiTTA, EfficientNet-B0, best-validation checkpoint \\
Primary / secondary outcome & macro-F1 / accuracy and $\DtoH$ \\
\bottomrule
\end{tabular}
\caption{Configuration of the feedback reliability and quantity experiment.}
\label{tab:grid-config}
\end{table}

\subsection{Statistical Analysis}
\label{sec:stats}
Let $F(\eta,B,s)$ denote the macro-F1 of the run with error rate $\eta$, budget $B$ and seed $s$. We test the two main effects with paired comparisons between the extreme levels of one factor, paired on the levels of the other factor and on the seed. For the noise effect, the paired differences are $\Delta_j=F(0.3,B,s)-F(0,B,s)$ over all $(B,s)$, giving $n=30$ pairs. For the budget effect, $\Delta_j=F(\eta,8,s)-F(\eta,1,s)$ over all $(\eta,s)$, giving $n=20$ pairs. With $\bar\Delta$ and $s_\Delta$ the mean and standard deviation of the paired differences, we report the paired $t$-statistic, the 95\% confidence interval and the paired effect size,
\begin{equation}
t=\frac{\bar\Delta}{s_\Delta/\sqrt{n}},\qquad
\mathrm{CI}_{95}=\bar\Delta\pm t_{0.975,\,n-1}\frac{s_\Delta}{\sqrt n},\qquad
d=\frac{\bar\Delta}{s_\Delta}.
\label{eq:paired}
\end{equation}
To test the interaction we fit a two-way analysis of variance (ANOVA) with both factors treated as categorical, since the budget response is not monotonic, and with the five seeds as replicates,
\begin{equation}
F(\eta,B,s)=\mu+a_\eta+b_B+(ab)_{\eta B}+\varepsilon_{\eta B s}.
\label{eq:anova}
\end{equation}
We complement it with a targeted contrast of the budget benefit $G_s(\eta)=F(\eta,8,s)-F(\eta,1,s)$ between $\eta=0$ and $\eta=0.3$ (two-sample $t$-test, five values per group), and with the Spearman rank correlation between $B$ and the per-$(B,s)$ noise cost $F(0,B,s)-F(0.3,B,s)$. For the baseline comparison, each method is compared with BN Stats by a paired $t$-test over seeds, with Holm correction across methods. We use $\alpha=0.05$ throughout and do not correct the grid analyses for multiple comparisons, since only the two main effects are interpreted as confirmed.

\section{Results}
\label{sec:results}

\subsection{Natural Domain Shift Reveals Deployment-Relevant Errors}
\label{sec:res-shift}

\begin{table}[t]
\centering
\small
\begin{tabular}{@{}lcccc@{}}
\toprule
Evaluation & Accuracy & Macro-F1 & $\DtoH$ & Healthy precision \\
\midrule
Source, 15\% held-out validation & 81.1\% & -- & -- & -- \\
Target, unadapted (4,992 images) & 78.8\% & 0.690 & 8.55\% & 0.405 \\
\bottomrule
\end{tabular}
\caption{The source model on target data before adaptation. The source held-out validation accuracy is reported from training-time model selection, for which only accuracy was recorded.}
\label{tab:shift}
\end{table}

Table~\ref{tab:shift} addresses RQ1. Within the target domain itself, aggregate accuracy and the class-level and safety-relevant metrics tell different stories. The unadapted model reaches 78.8\% target accuracy, about 2\pp below its 81.1\% held-out source accuracy, suggesting a mild shift. Yet target macro-F1 is only 0.690, and 8.55\% of diseased leaves, approximately 400 of the 4,676 diseased target images, are classified as healthy, more than the 316 genuinely healthy leaves in the stream. Healthy precision is correspondingly low (0.405), so roughly six in ten ``healthy'' verdicts on the target are diseased plants. CBSD contributes most of these errors (232 of 1,309 CBSD leaves, 17.7\%), and CBB loses the largest share of its own leaves to the healthy class (86 of 407, 21.1\%).

Accuracy hides this because the target is dominated by CMD (46.4\% of images), which the model recognizes well (recall 0.943), while the errors concentrate in the rarer classes. CGM is recognized reliably (F1 0.774, recall 0.753), so the naming discrepancy noted in Section~\ref{sec:setting} does not manifest as a performance problem in our data.

\subsection{Binary Feedback Helps Some TTA Methods, But Not All}
\label{sec:res-baselines}

\begin{table}[t]
\centering
\footnotesize
\setlength{\tabcolsep}{4pt}
\begin{tabular}{@{}lcccc@{}}
\toprule
Method & Feedback & Accuracy & Macro-F1 & $\DtoH$ \\
\midrule
BiTTA~\cite{lee2025bitta} & binary & \textbf{81.82} $\pm$ 0.38 & \textbf{0.729} $\pm$ 0.006 & 0.036 $\pm$ 0.002 \\
Unadapted (no TTA) & none & 78.77 $\pm$ 0.01 & 0.690 $\pm$ 0.000 & 0.086 $\pm$ 0.000 \\
BN Stats~\cite{nado2020bn} & none & 76.37 $\pm$ 0.10 & 0.670 $\pm$ 0.001 & 0.055 $\pm$ 0.001 \\
SAR~\cite{niu2023sar} & binary & 76.27 $\pm$ 0.15 & 0.669 $\pm$ 0.003 & 0.054 $\pm$ 0.001 \\
CoTTA~\cite{wang2022cotta} & binary & 76.28 $\pm$ 0.16 & 0.669 $\pm$ 0.001 & 0.055 $\pm$ 0.001 \\
TENT~\cite{wang2021tent} & binary & 78.20 $\pm$ 0.59 & 0.646 $\pm$ 0.008 & \textbf{0.025} $\pm$ 0.008 \\
EATA~\cite{niu2022eata} & binary & 72.93 $\pm$ 0.16 & 0.629 $\pm$ 0.004 & 0.053 $\pm$ 0.003 \\
SoTTA~\cite{gong2023sotta} & binary & 71.66 $\pm$ 1.61 & 0.613 $\pm$ 0.012 & 0.065 $\pm$ 0.010 \\
RoTTA~\cite{yuan2023rotta} & binary & 70.02 $\pm$ 0.50 & 0.591 $\pm$ 0.009 & 0.054 $\pm$ 0.004 \\
SimATTA\_BIN~\cite{gui2024atta}$^\dagger$ & binary & 75.10 & 0.569 & 0.025 \\
\bottomrule
\end{tabular}
\caption{Matched comparison on the target stream ($\eta=0$, $B=3$ for all feedback-using methods, online evaluation), mean $\pm$ standard deviation over five seeds, sorted by macro-F1. Accuracy is in \%. BiTTA values come from the $\eta=0$, $B=3$ cell of the main grid. $^\dagger$SimATTA\_BIN completed only seed 0. Seeds 1 to 4 terminated with NaN features in its clustering step on the first adaptation batch of this stream.}
\label{tab:baselines}
\end{table}

Table~\ref{tab:baselines} addresses RQ2. Two findings stand out. First, BiTTA is the only evaluated method whose macro-F1 exceeds not adapting at all. All seven feedback-augmented baselines land below the unadapted model's macro-F1 of 0.690, and so does BN Stats recalibration, which falls to 0.670. CoTTA and SAR lie within 0.12\pp of BN Stats, and neither differs significantly from it (Holm-corrected $p=0.22$ and $p=0.36$). Under this protocol and shift, adding binary-feedback losses to CoTTA and SAR is therefore not detectably different from unsupervised BN recalibration. BiTTA exceeds BN Stats by 5.94\pp (Holm-corrected $p<0.0001$) and exceeds the unadapted model by 3.95\pp.

Second, no single metric identifies the best method. TENT achieves the lowest $\DtoH$ (0.025, against 0.036 for BiTTA) but one of the lower macro-F1 scores (0.646), driven by weak CBB recall. SimATTA\_BIN shows a related trap. Its $\DtoH$ is also low (0.025), but its macro-F1 is the lowest in the table, and it fails to run to completion in four of five seeds. These cases illustrate why $\DtoH$ must be read together with class-balanced metrics.

\paragraph{Does the feedback actually matter?} A natural question is whether BiTTA's gain comes from the binary feedback or from its self-adaptation path on confident unqueried samples. To isolate the contribution of feedback, we re-ran BiTTA with $\eta=0.5$ (completely uninformative feedback, where each binary signal is a fair coin independent of the true label) at $B=3$ across five seeds, keeping all other settings identical. Mean macro-F1 collapsed to $0.585\pm0.072$, which is 14.5\pp below BiTTA with clean feedback (paired $t(4){=}{-}4.58$, $p=0.010$), 10.5\pp below the unadapted model ($t(4){=}{-}3.27$, $p=0.031$), and 8.5\pp below BN Stats ($t(4){=}{-}2.68$, $p=0.055$). Across-seed variability also grew by more than an order of magnitude (standard deviation 7.19\pp against 0.57\pp at $\eta=0$), with one seed collapsing to 46.3\% macro-F1. The feedback signal is therefore not incidental to BiTTA's performance here: informative feedback is what distinguishes BiTTA from both free recalibration and the unadapted model, and completely uninformative feedback actively degrades adaptation.

Based on this comparison we use BiTTA, the one method in our comparison that converts binary feedback into a macro-F1 gain over both BN recalibration and the unadapted model, to study feedback reliability and quantity.

\subsection{Feedback Reliability Controls Adaptation Quality}
\label{sec:res-noise}

\begin{table}[t]
\centering
\small
\setlength{\tabcolsep}{4.5pt}
\begin{tabular}{@{}lcccccc@{}}
\toprule
$\eta$ & $B=1$ & $B=2$ & $B=3$ & $B=4$ & $B=5$ & $B=8$ \\
\midrule
0.0 & 68.79 $\pm$ 1.87 & 71.75 $\pm$ 0.66 & 72.94 $\pm$ 0.57 & \textbf{73.18} $\pm$ 0.75 & 73.12 $\pm$ 0.55 & 72.99 $\pm$ 0.42 \\
0.1 & 67.90 $\pm$ 2.63 & 70.26 $\pm$ 0.77 & 70.41 $\pm$ 1.02 & 71.68 $\pm$ 0.87 & 71.59 $\pm$ 0.98 & \textbf{72.34} $\pm$ 0.68 \\
0.2 & 66.44 $\pm$ 2.62 & 66.70 $\pm$ 3.21 & 69.80 $\pm$ 1.33 & 70.36 $\pm$ 1.30 & 70.69 $\pm$ 0.88 & \textbf{71.10} $\pm$ 0.42 \\
0.3 & 63.45 $\pm$ 1.90 & 67.72 $\pm$ 1.84 & 66.68 $\pm$ 1.08 & 67.15 $\pm$ 2.44 & 69.66 $\pm$ 0.80 & \textbf{69.94} $\pm$ 0.43 \\
\bottomrule
\end{tabular}
\caption{BiTTA macro-F1 (\%) on the target stream, mean $\pm$ standard deviation over seeds $\{0,1,2,3,4\}$. The highest mean in each row is in bold. These are descriptive statistics, and overlapping standard deviations do not imply statistical equivalence.}
\label{tab:grid}
\end{table}

\begin{table}[t]
\centering
\footnotesize
\setlength{\tabcolsep}{4pt}
\begin{tabular}{@{}lcccc@{}}
\toprule
Test & $n$ & Estimate [95\% CI] & Statistic & $p$ \\
\midrule
Noise, $\eta{=}0.3$ minus $\eta{=}0$ (paired) & 30 & $-4.69$\pp{} $[-5.33,\,-4.06]$ & $t(29){=}15.17$, $d{=}{-2.77}$ & $<0.0001$ \\
Budget, $B{=}8$ minus $B{=}1$ (paired) & 20 & $+4.95$\pp{} $[+3.83,\,+6.06]$ & $t(19){=}9.31$, $d{=}{+2.08}$ & $<0.0001$ \\
\midrule
ANOVA, $\eta$ & 120 & -- & $F(3,96){=}55.69$ & $<0.0001$ \\
ANOVA, $B$ & 120 & -- & $F(5,96){=}30.01$ & $<0.0001$ \\
ANOVA, $\eta\times B$ & 120 & -- & $F(15,96){=}1.66$ & $0.074$ \\
\midrule
Benefit $G(0.3)$ vs.\ $G(0)$ & 5+5 & $+6.49$ vs.\ $+4.20$\pp & $t(8){=}1.74$ & $0.120$ \\
Spearman, $B$ vs.\ noise cost & 30 & $\rho{=}{-0.52}$ & -- & $0.0036$ \\
\bottomrule
\end{tabular}
\caption{Statistical tests on the 120-run grid (Section~\ref{sec:stats}). The two main effects are statistically established. The interaction trends in the suggested direction (ANOVA $p=0.074$, Spearman $p=0.0036$), but the targeted contrast does not reach significance.}
\label{tab:stats}
\end{table}

Tables~\ref{tab:grid} and~\ref{tab:stats} address the reliability half of RQ3. Feedback noise has a large and statistically significant main effect. Moving from clean feedback to $\eta=0.3$ reduces macro-F1 by 4.69\pp on average over the 30 budget and seed pairs (95\% CI $[-5.33,-4.06]$, $p<0.0001$, $d=-2.77$). At every budget the mean at $\eta=0.3$ lies below the mean at $\eta=0$, and the cell means decrease monotonically with $\eta$ at five of the six budgets. The exception is $B=2$, where $\eta=0.3$ (67.72\%) exceeds $\eta=0.2$ (66.70\%). Noise also tends to increase the spread across seeds. At $\eta=0$ the standard deviations lie between 0.42 and 1.87\pp (mean 0.80\pp), whereas at $\eta=0.3$ they lie between 0.43 and 2.44\pp (mean 1.42\pp). Under noisy feedback a single adaptation run is therefore less predictable, which matters in deployment where a single run is all one gets.

The size of the noise effect is best understood relative to what extra queries buy. In our grid, eight noisy queries per batch at $\eta=0.3$ (69.94\%) exceed a single clean query (68.79\%) but remain below two clean queries (71.75\%). With mildly noisy feedback ($\eta=0.1$), every budget of $B\geq2$ exceeds the clean $B=1$ mean. These cell-mean comparisons are not formally tested, but they indicate that, over the studied ranges, feedback reliability and feedback quantity are of comparable consequence.

\subsection{Query Budget Improves Adaptation, But Not Monotonically}
\label{sec:res-budget}

\begin{figure}[t]
\centering
\includegraphics[width=0.68\linewidth]{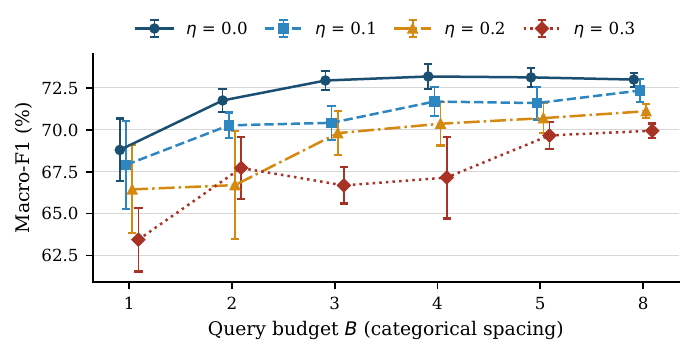}
\caption{BiTTA macro-F1 against query budget for each feedback error rate (mean $\pm$ standard deviation over five seeds; points are slightly offset horizontally for readability). Budgets are spaced categorically. At $\eta\le0.2$ the curves rise with only small reversals, whereas at $\eta=0.3$ the curve dips at $B=3$ and $B=4$.}
\label{fig:curves}
\end{figure}

Increasing the query budget from $B=1$ to $B=8$ produced a significant paired improvement of 4.95\pp (95\% CI $[+3.83,+6.06]$, $p<0.0001$, $d=+2.08$, Table~\ref{tab:stats}). Figure~\ref{fig:curves} shows that the path between these endpoints depends on the noise level. With $\eta\leq0.1$, mean macro-F1 rises close to monotonically, with reversals of at most 0.2\pp, and at $\eta=0$ it plateaus within 0.2\pp between $B=4$ and $B=8$. At $\eta=0.2$ the curve rises monotonically across the full range (66.44\% to 71.10\%). At $\eta=0.3$, $B=3$ (66.68\%) falls below $B=2$ (67.72\%), and $B=4$ (67.15\%) also remains below $B=2$. This is the one clear dip in the five-seed grid.

The location of instability is itself not stable. In an earlier three-seed version of this grid, run before the target stream was deduplicated (Appendix~\ref{app:prelim}), $B=5$ showed the largest standard deviation under noise and was the least stable budget. In the five-seed grid, the standard deviation of $B=5$ at $\eta=0.2$ and $\eta=0.3$ is 0.88 and 0.80\pp, among the most stable in the grid, while $B=4$ at $\eta=0.3$ now shows a comparatively high standard deviation (2.44\pp). Because both the number of seeds and the stream changed between the two experiments, this does not isolate the cause, but it is consistent with the earlier dip being sampling variability rather than a property of $B=5$. We do not identify an optimal budget.

\subsection{Feedback Noise $\times$ Query Budget}
\label{sec:res-interaction}

\begin{figure}[t]
\centering
\includegraphics[width=0.78\linewidth]{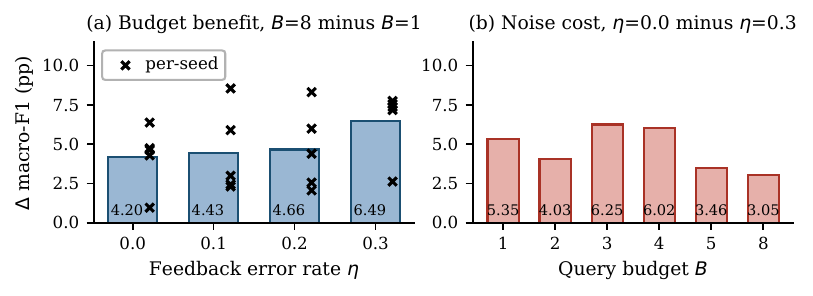}
\caption{Descriptive views of the noise $\times$ budget relationship, computed from the cell means of Table~\ref{tab:grid}. (a) Macro-F1 gain from $B=1$ to $B=8$ at each noise level, with the five per-seed differences shown beside each bar. (b) Macro-F1 lost when moving from $\eta=0$ to $\eta=0.3$ at each budget. Formal support for an interaction is mixed (Table~\ref{tab:stats}).}
\label{fig:interaction}
\end{figure}

The last part of RQ3 asks whether more queries matter more when feedback is noisier. Descriptively, the budget benefit $B=8$ minus $B=1$ rises from 4.20\pp at $\eta=0$ to 4.43\pp at $\eta=0.1$, 4.66\pp at $\eta=0.2$ and 6.49\pp at $\eta=0.3$ (Figure~\ref{fig:interaction}a). The noise cost, $\eta=0$ minus $\eta=0.3$, is generally smaller at larger budgets, falling from 5.35\pp at $B=1$ to 3.05\pp at $B=8$, although not monotonically across the intermediate budgets (Figure~\ref{fig:interaction}b).

The formal evidence for an interaction is mixed. The Spearman rank correlation between budget and noise cost is statistically significant ($\rho=-0.52$, $p=0.0036$), consistent with larger query budgets buffering more of the cost of unreliable feedback. The $\eta\times B$ term of the two-way ANOVA does not reach significance ($F=1.66$, $p=0.074$), and neither does the targeted contrast between the budget benefits at $\eta=0.3$ and $\eta=0$ ($t=1.74$, $p=0.120$). We read this as suggestive evidence for an interaction, stronger than in our earlier three-seed experiment, where no test reached significance, but not uniformly supported, and we do not claim that query quantity compensates for feedback unreliability.

\begin{table}[t]
\centering
\small
\setlength{\tabcolsep}{4.5pt}
\begin{tabular}{@{}lcccccc@{}}
\toprule
$\eta$ & $B=1$ & $B=2$ & $B=3$ & $B=4$ & $B=5$ & $B=8$ \\
\midrule
0.0 & 3.67 $\pm$ 0.23 & 3.58 $\pm$ 0.59 & 3.56 $\pm$ 0.23 & 3.45 $\pm$ 0.15 & 3.50 $\pm$ 0.15 & \textbf{3.28} $\pm$ 0.16 \\
0.1 & 3.72 $\pm$ 0.91 & 3.63 $\pm$ 0.40 & 3.89 $\pm$ 0.49 & 3.60 $\pm$ 0.16 & 3.60 $\pm$ 0.35 & \textbf{3.35} $\pm$ 0.35 \\
0.2 & 4.04 $\pm$ 1.29 & 3.82 $\pm$ 1.07 & 4.15 $\pm$ 0.42 & 3.86 $\pm$ 0.40 & \textbf{3.64} $\pm$ 0.26 & 3.60 $\pm$ 0.29 \\
0.3 & 4.50 $\pm$ 1.38 & 3.76 $\pm$ 0.91 & 3.94 $\pm$ 1.53 & \textbf{3.49} $\pm$ 0.66 & 3.88 $\pm$ 0.46 & 3.60 $\pm$ 0.64 \\
\bottomrule
\end{tabular}
\caption{BiTTA disease-to-healthy error (\%) on the target stream across the grid, mean $\pm$ standard deviation over five seeds. The lowest mean in each row is in bold. $\DtoH$ is substantially below the unadapted baseline (8.55\%) at every cell.}
\label{tab:grid-d2h}
\end{table}

Table~\ref{tab:grid-d2h} reports $\DtoH$ across the same grid. The qualitative pattern mirrors macro-F1: $\DtoH$ tends to rise with noise and fall with budget, with larger budgets (especially $B=8$) achieving the lowest means at every noise level. Across-seed variability under noise is again elevated: at $\eta=0.3$ the standard deviation reaches 1.53\pp at $B=3$ against 0.46\pp at $B=5$, and the ordering of adjacent budgets is not stable. Importantly, every cell in the grid reduces $\DtoH$ substantially below the unadapted baseline of 8.55\%, so even noisy, low-budget feedback moves the safety-relevant metric in the right direction, in contrast to its effect on macro-F1.

\section{Discussion}
\label{sec:discussion}

\subsection{Implications for Feedback-Driven TTA}
Three observations follow from our experiments. First, binary feedback is not automatically useful under this natural shift. None of the seven feedback-augmented baselines exceeded the macro-F1 of simply not adapting at all, and even BN recalibration, which uses no feedback, falls 2\pp below the unadapted model. Converting feedback into improvement appears to depend on how a method selects and uses queried samples. Second, for the one method that did benefit, both the reliability and the quantity of feedback have large, statistically supported main effects. Third, the relation between the two is not a simple ``more queries compensate for noise'' story. Under noise, performance is not strictly monotonic in budget, run-to-run variability tends to grow, and the interaction is suggested by one test (Spearman $\rho=-0.52$, $p=0.004$) but not confirmed by the others (ANOVA $p=0.074$, targeted contrast $p=0.120$).

Our results also show that accuracy can mask deployment-relevant degradation. In our data, aggregate metrics concealed degradation before adaptation (an accuracy gap of about 2\pp alongside more diseased leaves labeled healthy than there were healthy leaves) and after it (TENT and SimATTA\_BIN, Section~\ref{sec:res-baselines}). The converse trap exists as well. In a preliminary single-seed sweep on the stream before deduplication, the run at $\eta=0.3$ and $B=1$ produced the lowest $\DtoH$ of that sweep (0.002) because the model had nearly stopped predicting healthy (healthy recall 0.038), not because it had become safer (Appendix~\ref{app:prelim}). The class imbalance of the target stream, with healthy leaves forming only 6.3\% of the images, amplifies both effects. We therefore recommend that evaluations of TTA in agricultural diagnosis report macro-F1 as the primary outcome and pair $\DtoH$ with healthy precision and recall, rather than relying on accuracy or on any single safety metric.

\subsection{The Role of Feedback Quality and Quantity}
Under Eq.~\eqref{eq:noise}, each flipped signal actively pushes the model in the wrong direction, either away from a correct prediction or towards an incorrect one. This helps explain why noise reduces both the mean and the stability of adaptation. Additional queries help on average, and the descriptive pattern is compatible with more queries partially averaging out noise. Over the studied ranges, improving reliability from $\eta=0.3$ to $\eta=0$ is worth about the same on average (4.69\pp) as raising the budget from 1 to 8 queries per batch (4.95\pp). This compares magnitudes of different contrasts, not costs, so it is not an optimized trade-off.

\subsection{Operational Implications}
For practitioners considering feedback-driven TTA for crop disease diagnosis, our results suggest four cautious implications, valid for the single task and method studied. (i)~A method should be verified to improve on the unadapted model, and not only on BN recalibration, before annotation effort is spent, since in our comparison all methods but one did not. (ii)~Annotation protocols that increase the reliability of confirmations, such as training or cross-checking the people who provide feedback, may deserve as much attention as increasing the number of queries. (iii)~Under noisy feedback, a single adaptation run can vary by several points of macro-F1 across seeds, so deployments should monitor class-level behavior rather than assume a stable outcome. (iv)~We do not recommend a specific query budget. The budgets that performed best under noise in our grid correspond to labeling a quarter to half of the stream, which may be unrealistic in the field, and the ordering of intermediate budgets was not stable across our experiments. In practical terms, $B=8$ on batches of 16 implies roughly one annotator confirmation for every two deployed predictions, more plausible for a calibration phase or periodic recalibration than for steady-state deployment, whereas $B=1$ to $B=2$ corresponds to 6--12\% of predictions and may be sustainable in the field with limited extension-officer time.

\section{Conclusion}
\label{sec:conclusion}
Our evidence has several important limits. First, we study a single agricultural classification task, EfficientNet-B0, and one source model, so the findings may not generalize to other crops, architectures, or diseases. Second, the natural shift covers two survey collections and one transfer direction. Third, feedback noise is simulated as symmetric, class-independent flipping rather than collected from human annotators, while real feedback may exhibit class-dependent errors and abstention. Fourth, our five seeds control adaptation-time randomness and stream order but share one source checkpoint, so source-training variance is not captured. Fifth, both BiTTA's uncertainty-based query selection and its self-adaptation path rely on MC-dropout, whose reliability as an epistemic uncertainty estimator has been questioned in prior work; this could affect which samples are queried and how confidently unqueried samples are adapted. Finally, SimATTA\_BIN completed only one of five seeds, adaptation and evaluation occur on the same target stream under an online protocol, and the BiTTA hyperparameters were not tuned. Natural extensions include comparison against more recent normalization variants such as TTN, TEMA and AQR, which have been reported to outperform vanilla BN recalibration under small online batches; sensitivity analyses over the batch size $M$ and the number of MC-dropout passes $N$; a second architecture and a second natural-shift dataset pair; a stress-test of the CGM label mapping; and a human-in-the-loop study that replaces the symmetric flip-noise model with real annotator confirmations.

Within these limits, our study shows that under a natural cross-year shift in cassava disease classification, aggregate accuracy suggested a negligible shift while macro-F1 and the disease-to-healthy error revealed substantial deployment-relevant degradation. In a matched five-seed comparison, BiTTA was the only evaluated method that improved macro-F1 over the unadapted model, while all other methods, including free batch-normalization recalibration, fell below it. In a five-seed factorial experiment, feedback reliability and query quantity both had large, significant main effects on BiTTA ($-4.7$ and $+4.9$ percentage points). The response to intermediate budgets was not strictly monotonic under noise, and the larger benefit of queries under noisy feedback was supported by a rank correlation but not by a formal interaction test. Whether additional queries can compensate for unreliable feedback therefore remains an open question for such broader evaluation.

\bibliography{references}

\appendix
\section*{Appendix}

\section{Implementation and Reproduction Details}
\label{app:impl}

\paragraph{Environment.} All runs used the official BiTTA code base, updated to run under PyTorch 2.11.0 with CUDA 12.8 instead of the pinned PyTorch 1.11 environment. Reproduction and source training were run on an NVIDIA T4 GPU. Adaptation initially ran out of memory on the T4, because the MC-dropout forward passes in the reference implementation are not wrapped in \texttt{no\_grad} and are expensive at $224\times224$ with EfficientNet-B0, so all cassava adaptation runs use an NVIDIA L4 GPU rather than a smaller adaptation batch.

\paragraph{Reproduction on CIFAR-10-C.} Before touching cassava data, we reproduced BiTTA on CIFAR-10-C with the released pretrained weights (seed 0). Table~\ref{tab:cifar} lists the per-corruption accuracy. The average of 87.12\% matches the high-80s range reported for BiTTA on CIFAR-10-C~\cite{lee2025bitta}, and the difficulty ordering is as expected, with noise corruptions and glass blur hardest. This indicates that the port to the newer PyTorch version did not change the behavior of the reinforcement-learning loss or MC-dropout code. The released checkpoints for CIFAR-10 are stored per seed, so the checkpoint path in the run script was changed accordingly.

\begin{table}[h]
\centering
\small
\setlength{\tabcolsep}{3pt}
\begin{tabular}{@{}lclclclc@{}}
\toprule
Corruption & Acc. & Corruption & Acc. & Corruption & Acc. & Corruption & Acc. \\
\midrule
Gaussian noise & 76.10 & Glass blur & 76.72 & Frost & 90.72 & Elastic & 85.60 \\
Shot noise & 84.49 & Motion blur & 88.10 & Fog & 90.38 & Pixelate & 92.53 \\
Impulse noise & 79.06 & Zoom blur & 91.27 & Brightness & 94.54 & JPEG & 88.15 \\
Defocus blur & 87.01 & Snow & 89.03 & Contrast & 93.15 & \textbf{Average} & \textbf{87.12} \\
\bottomrule
\end{tabular}
\caption{BiTTA reproduction on CIFAR-10-C (accuracy in \%, seed 0).}
\label{tab:cifar}
\end{table}

\paragraph{Data loading.} The two cassava collections are added to the code base as two domains of one dataset configuration, following the existing PACS loader. The 2020 images, distributed as a flat folder with a label file, are reorganized into per-class folders with the same names as the iCassava 2019 folders using symbolic links, so that both domains receive identical class indices.

\paragraph{EfficientNet-B0 with inference-time dropout.} The reference code provides ResNet and ViT backbones only. We implemented an EfficientNet-B0 variant that applies dropout with \texttt{training=True} inside the forward pass at four points, after successive groups of MBConv stages and after the head convolution, mirroring the four injection points of the ResNet dropout variant. A sanity check confirmed that two forward passes on the same input in evaluation mode give different outputs and that the output has five classes.

\paragraph{Source training.} The training loop of the reference code used no validation split and saved only the last checkpoint. A first run therefore reported accuracy on its own training images. We set a random 15\% validation split for the source domain and added saving of the best checkpoint by validation accuracy. In the resulting 30-epoch run, validation accuracy peaked at 81.10\% at epoch 23, while training accuracy kept rising, a typical overfitting signature, so the epoch-23 checkpoint is used throughout.

\paragraph{Adaptation.} Adaptation uses an update interval and memory size of 16 samples, $N=4$ MC-dropout passes, $\alpha=\beta=1$ and one epoch per batch. All other settings follow the reference implementation.

\section{Baseline Implementation Notes}
\label{app:baselines}
Running the baselines in our environment required the following changes, none of which alters an algorithm. (i)~The complementary cross-entropy loss used to give baselines binary feedback was compiled with \texttt{torch.jit.script}, which failed in our CUDA environment. Removing the decorator fixed TENT, SAR and SoTTA. (ii)~Deprecated arguments of \texttt{RandomAffine} were replaced by their current names in CoTTA and in the shared augmentation utilities, which fixed CoTTA and RoTTA. (iii)~EATA computes Fisher information on a dataset-specific calibration subset, and we added a cassava branch mirroring the existing PACS branch. (iv)~EATA's model configuration always uses batch statistics in BN, unlike the other methods, which respect the corresponding option. Its saved checkpoint therefore has no meaningful running statistics, which is one reason all adaptation results are computed from the recorded online predictions rather than from reloaded checkpoints.

\section{Preliminary Results and Superseded Interpretations}
\label{app:prelim}
We report two earlier stages of the analysis for transparency. Both were run on the target stream before duplicate screening (5,656 images) and are not comparable with the results of Section~\ref{sec:results}.

\paragraph{Diagnostic re-evaluation of an adapted checkpoint.} In a preliminary BiTTA run (single seed, default feedback settings), we re-evaluated the final adapted checkpoint on the full target stream to see which errors adaptation changes. This re-evaluation uses a model that has already adapted on the same samples, so it is a diagnostic, not an independent test, and it is not comparable with the online results of Section~\ref{sec:results}. It gave macro-F1 0.795 and $\DtoH$ 2.38\% (unadapted on that stream, 0.702 and 7.72\%), and the online running accuracy of that run was 86.4\%. Healthy precision rose from 0.398 to 0.668. The class-level changes were more informative than the aggregates. CBB recall moved only from 0.451 to 0.500. CBB leaves called healthy fell from 92 of 466 (19.7\%) to 27 (5.8\%), but CBB leaves called CBSD rose from 71 to 136 (29.2\%), so the CBB error shifted to another disease class rather than disappearing. CMD recall decreased slightly from 0.946 to 0.921.

\paragraph{Early budget grids.} A first sweep with $\eta\in\{0,0.1,0.2,0.3\}$ and $B\in\{1,3,5\}$ was run with seed 0 only, before the online evaluation protocol of Section~\ref{sec:protocol} was adopted. It suggested that $B=5$ was uniformly best, and it contained the collapsed run at $\eta=0.3$, $B=1$ mentioned in Section~\ref{sec:discussion} (macro-F1 0.559, $\DtoH$ 0.002, healthy recall 0.038). Repeating that grid with three seeds suggested instead that $B=3$ and $B=5$ were indistinguishable. A three-seed version of the full grid with $B\in\{1,2,3,4,5,8\}$ then showed non-monotonic dips at $B=5$ under noise, with $B=5$ the least stable budget. The five-seed grid on the deduplicated stream reported in the main paper does not reproduce these patterns (Section~\ref{sec:res-budget}), which is consistent with the earlier non-monotonicity being sampling variability. We report only the five-seed results as findings.

\end{document}